\documentclass[10pt,twocolumn,letterpaper]{article}

\usepackage[pagenumbers]{cvpr} 

\usepackage{cuted} 

\usepackage{currfile} 

\usepackage{caption} 

\usepackage{multirow}
\usepackage{tcolorbox}
\usepackage{inconsolata}

\definecolor{cvprblue}{rgb}{0.21,0.49,0.74}
\usepackage[pagebackref,breaklinks,colorlinks,allcolors=cvprblue]{hyperref}

\usepackage[capitalize]{cleveref}
\crefname{section}{Sec.}{Secs.}
\Crefname{section}{Section}{Sections}
\crefname{figure}{Fig.}{Figs.}
\Crefname{figure}{Fig.}{Figs.}
\Crefname{table}{Tab.}{Tabs.}
\crefname{table}{Tab.}{Tabs.}

\def\confName{CVPR}
\def\confYear{2027}

\title{ProxyCam: Extreme-View Video Reshooting with Proxy Representation}

\author{
Seonggwan Ko\quad
Cunjian Chen\quad
Tien-Tsin Wong\\
Monash University\\
\href{https://seonggwanko.github.io/projects/proxycam}{\fontfamily{cmtt}\selectfont https://seonggwanko.github.io/projects/proxycam}
}

\begin{document}
\maketitle
\begin{strip}
\par\vspace*{-18pt}
\centering
\includegraphics[width=0.94\linewidth]{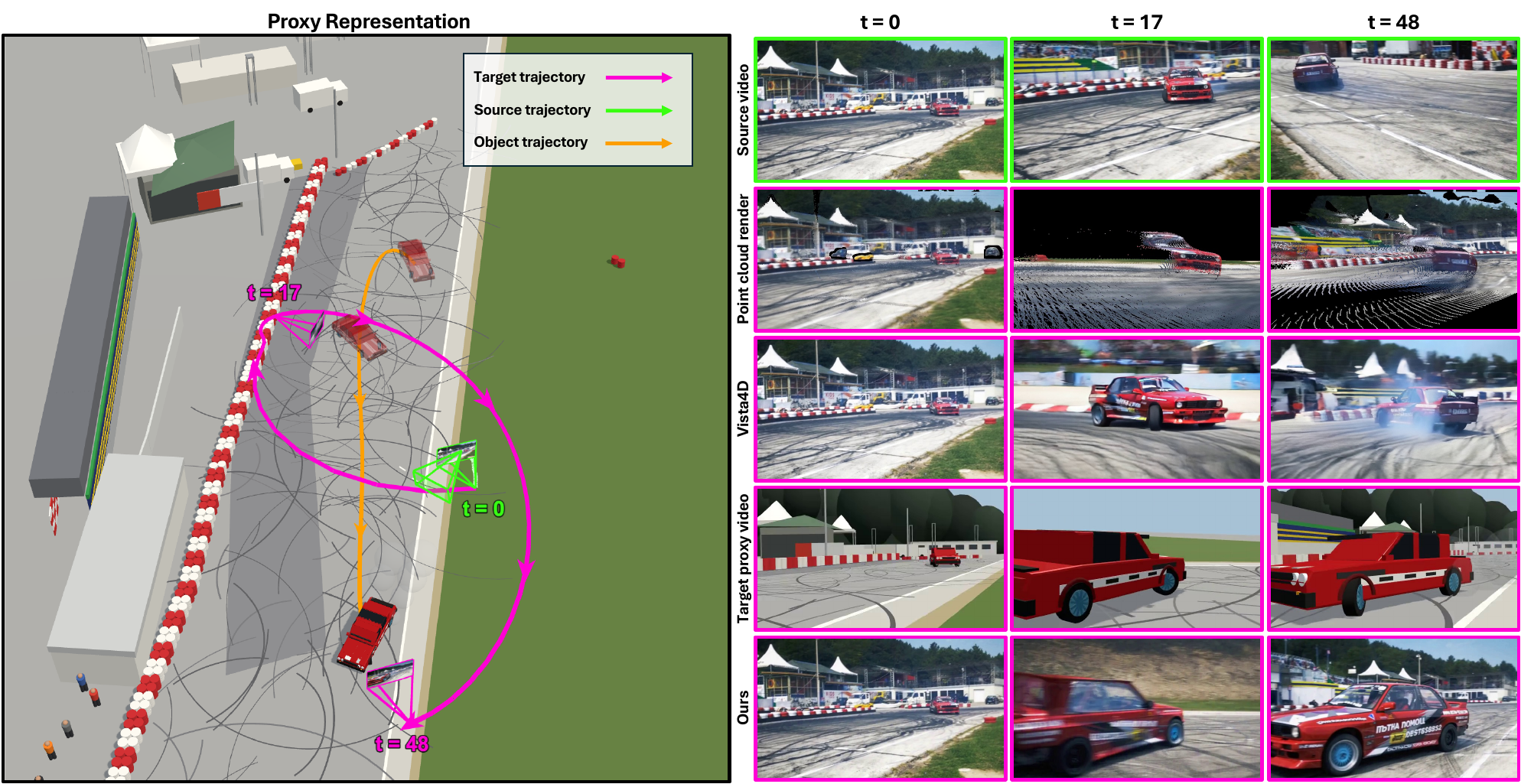}
\captionsetup{hypcap=false}
\captionof{figure}{\textbf{Extreme-view video reshooting with coarse proxies.} Our proxy representation composed of basic 3D primitives provides structural and motion guidance without detailed scene reconstruction. ProxyCam follows target camera trajectories under extreme viewpoint changes while synthesizing newly revealed regions consistently with the source video. Best viewed in color.
}
\captionsetup{hypcap=true}
\label{fig:teaser}%
\end{strip}

\begin{abstract}
We propose ProxyCam, a proxy-conditioned framework for video reshooting under extreme viewpoint changes. 
This requires accurately inferring how scene content appears from a new viewpoint and synthesizing previously unseen regions while preserving consistency with the source video.
Existing camera-conditioned methods struggle to infer target-view structure from ambiguous geometric cues, while reconstruction-based methods provide insufficient guidance in regions missing from the recovered geometry.
We find that coarse proxies composed of basic 3D primitives provide sufficient structural and motion guidance to reposition source content in target views and consistently synthesize previously unseen regions, without requiring detailed scene reconstruction.
We use an off-the-shelf multimodal large language model to construct animated proxies from the source video, and render them along the source and target camera trajectories. 
To support training, we construct a proxy dataset pairing source and target proxy videos with their corresponding videos.
We then fine-tune a pretrained video model with LoRA on this dataset to establish associations between source content and target views, even under extreme viewpoint changes.
Extensive experiments demonstrate that ProxyCam generates faithful extreme-view videos with significantly more accurate camera control than existing methods.
We further analyze how proxy simplification and perturbation affect camera control, and demonstrate how proxy completion controls the content of newly revealed regions.
The code and dataset will be released on the \href{https://seonggwanko.github.io/projects/proxycam}{project page}.
\end{abstract}    
\section{Introduction}
\label{sec:intro}

Camerawork shapes how filmmakers convey their intent. Once a video is captured, physically reshooting it along a different camera trajectory can be costly or even impossible. Video reshooting enables creators to change the camera trajectory computationally after filming.
Given a source video and a target camera trajectory, it generates a novel-view video that follows the target trajectory while preserving the source’s appearance, geometry, and motion.
This work focuses on extreme-view video reshooting, where large departures from the source viewpoint reveal unobserved regions.
A key challenge is synthesizing newly revealed regions while maintaining spatial and temporal consistency with the source content.

Existing methods broadly fall into camera-conditioned and explicit geometry reconstruction approaches. Camera-conditioned methods~\cite{hoorick2024gcd,bai2025recammaster,park2026redirector,li2026cameraanything,hoorick2026anyview,fu2026plenoptic,xu2026realcam} synthesize novel-view videos utilizing learned video priors without explicitly reconstructing geometry, but can suffer from shape distortion, incorrect spatial relationship, and temporal inconsistency.
On the other hand, reconstruction-based methods~\cite{ren2025gen3c,yu2025trajectorycrafter,hu2025ex4d,lin2026vista4d,lan2026holo4d} project geometry (e.g. point cloud) recovered from the source video into target views to guide the generation. This improves geometric consistency at the cost of reconstruction. However, the reconstructed geometry is typically incomplete, leaving unseen regions insufficiently constrained. 
Extreme viewpoint changes ({\em extreme-view}) further exacerbate this limitation. At $t=17$ and $t=48$ in~\cref{fig:teaser}, Vista4D~\cite{lin2026vista4d} depicts the vehicle from the source rather than the intended target viewing direction.

Recent works~\cite{xing2025motioncanvas,bhat2026loosecontrolvideo,chen2026codeworldmodel} demonstrate that coarse spatial controls can guide video generation. Extreme-view video reshooting poses a further challenge: {\em preserving an existing scene’s appearance and dynamics while consistently synthesizing newly revealed regions}. To address this, we propose ProxyCam, which recovers {\em highly simplified proxies} composed of basic 3D primitives and their motion trajectories from the source video. Our key finding is that detailed reconstruction is {\em unnecessary} for this task. These coarse proxies provide sufficient structural and motion guidance for source preservation and consistent novel-content synthesis, as demonstrated by our result in~\cref{fig:teaser}.

Our method first uses an off-the-shelf multimodal large language model to approximate the source video’s scene content and motion with basic 3D primitives and their motion trajectories. 
These animated proxies can be rendered along arbitrary camera trajectories to produce proxy videos. 
ProxyCam takes the source video and two proxy videos: a {\em source proxy video} rendered along the original camera trajectory and a {\em target proxy video} rendered along the target camera trajectory, to guide the generation of the target extreme-view video.
To synthesize the target video, we fine-tune MiniMax H3~\cite{minimax2026h3} with LoRA~\cite{hu2022lora} to take the source video as appearance and motion reference, and the proxy videos as geometric guidance.
For ProxyCam, we build a dataset pairing source and target videos with proxy videos.

We compare ProxyCam with existing methods under extreme viewpoint changes, demonstrating more accurate camera control while maintaining comparable visual quality. We further analyze the effects of proxy simplification and perturbations on camera control.
Finally, completing the coarse proxies enables semantic control over the layout and content of regions unseen in the source video.

Our contributions are summarized as follows:

\begin{itemize}
    \item We introduce ProxyCam, a video reshooting framework that learns to synthesize the target trajectory video using a coarse proxy representation.
    \item We conduct extensive experiments to evaluate camera trajectory accuracy and source content preservation under large viewpoint changes, varying degree of proxy simplification, and perturbation.
    \item We demonstrate semantically plausible completion of regions unobserved in the source video through proxy editing and provide a proxy dataset that pairs source and target videos with corresponding proxy videos.
\end{itemize}

\begin{figure*}[t]  
\centering  
\includegraphics[width=1\textwidth]{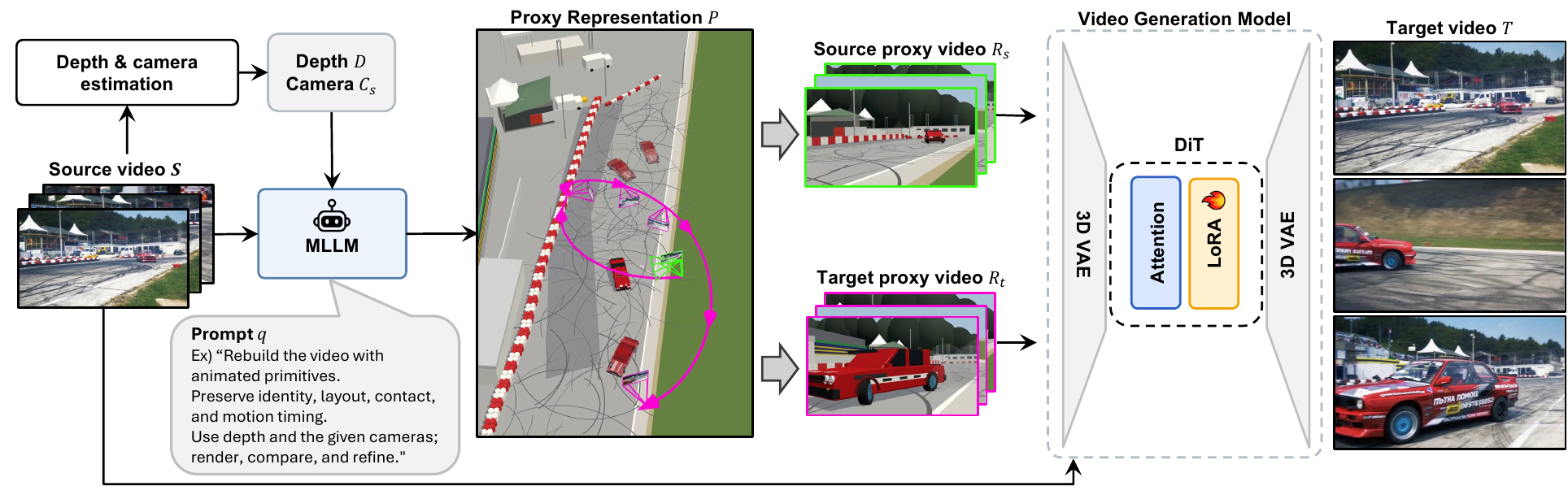}  
\caption{\textbf{Overview of ProxyCam.} An off-the-shelf MLLM constructs an animated proxy from the source video with estimated depth and source cameras as spatial references. Rendering the proxy along the source and target camera trajectories produces paired proxy videos. A pretrained video model is conditioned on the source video and both proxy videos to generate the target video. 
}  
\label{fig:method}
\end{figure*} \section{Related Work}
\label{sec:related_work}
\subsection{Camera-conditioned Video Reshooting}
Camera-conditioned approaches~\cite{hoorick2024gcd,bai2025recammaster,park2026redirector,li2026cameraanything,hoorick2026anyview,fu2026plenoptic,xu2026realcam} implicitly infer target-view structural content from the source video and camera parameters. 
ReCamMaster~\cite{bai2025recammaster} learns from synthetic video pairs, conditioning generation on the source video and target camera poses.
ReDirector~\cite{park2026redirector} uses rotary positional encoding to capture relative source-target camera trajectories, improving spatiotemporal alignment. 
CameraAnything~\cite{li2026cameraanything} incorporates both camera intrinsics and extrinsics for broader camera control. 
These methods must learn to interpret camera motion relative to scene scale and disentangle it from object motion. 
However, the scarcity of paired videos with extreme viewpoint changes limits supervision for accurate camera control.

\subsection{Reconstruction-Based Video Reshooting}
Reconstruction-based approaches~\cite{yu2024viewcrafter,zhang2025recapture,jeong2025reangleavideo,ren2025gen3c,yu2025trajectorycrafter,hu2025ex4d,chen2025postcam,cao2026freeorbit4d,lin2026vista4d,wizadwongsa2026sierpinskicam,lan2026holo4d} render the recovered scene geometry to guide video generation. 
GEN3C~\cite{ren2025gen3c} renders a 3D cache to provide target-view structural guidance, while TrajectoryCrafter~\cite{yu2025trajectorycrafter} jointly conditions video diffusion on point cloud renderings and the source video. 
EX-4D~\cite{hu2025ex4d} constructs a watertight depth mesh at the target view and masks occluded regions. 
FreeOrbit4D~\cite{cao2026freeorbit4d} completes foreground geometry using an object-centric multi-view diffusion model, while Vista4D~\cite{lin2026vista4d} accumulates static point clouds across frames. 
Holo4D~\cite{lan2026holo4d} reconstructs 3D point tracks from the source video and reprojects them onto the target view to provide geometry and appearance cues.

However, geometry reconstructed from the source video often leaves unseen regions incomplete, providing insufficient guidance under extreme viewpoint changes. 
Depth estimation errors further distort the projected geometry.
ProxyCam instead uses coarse proxies composed of basic 3D primitives and motion trajectories to guide video generation. 
These proxies provide scene layout and approximate motion even in newly revealed regions.

\subsection{Video Generation with Coarse Spatial Control}
Coarse spatial control approaches~\cite{xing2025motioncanvas,gu2025diffusionasshader,chen2025perceptionascontrol,bhat2026loosecontrolvideo,chen2026codeworldmodel,liang2026codevideomodel,xu2026proxy2world} guide video generation with simplified representations of scene layout and motion. MotionCanvas~\cite{xing2025motioncanvas} uses sparse point trajectories as motion conditions for video generation. LooseControlVideo~\cite{bhat2026loosecontrolvideo} represents spatial layout and object trajectories with oriented 3D boxes. CWM~\cite{chen2026codeworldmodel} uses coarse primitive renderings as conditions for generating visual observations of evolving world states. Proxy2World~\cite{xu2026proxy2world} uses depth maps rendered from scene proxies with camera conditions to control the scene in generated worlds.

These studies demonstrate the potential of coarse spatial guidance for video generation.
We focus on extreme-view video reshooting, which requires preserving an observed video's appearance and dynamics across large viewpoint changes while synthesizing newly revealed regions.
To this end, we approximate the source video using basic 3D primitives and their motion trajectories.
The proxy should provide sufficient guidance for target-view synthesis despite its simplified geometry and appearance.
We further investigate the effects of proxy simplification and perturbations on camera control and visual quality.

 \section{Method}
\label{sec:method}

ProxyCam generates a target video $T$ from a source video $S$ and a target camera trajectory $C_t$.
The target video $T$ depicts the same scene and motion as $S$ from the target views $C_t$.
In~\cref{sec:method_proxy_representation}, we construct an animated proxy $P$ and render it along both camera trajectories to obtain the source proxy video $R_s$ and target proxy video $R_t$.
In~\cref{sec:method_video_generation}, we condition a pretrained video diffusion model on $S$, $R_s$, and $R_t$ to generate $T$.
\cref{fig:method} illustrates the overall pipeline.

\subsection{Proxy Generation}
\label{sec:method_proxy_representation}

We represent the scene and its motion with a proxy composed of simple 3D geometric primitives, such as ellipsoids, cylinders, and boxes~(\cref{tab:proxy_primitives}), with motion defined by their trajectories over time. 
These animated proxies can be rendered from target viewpoints without detailed scene reconstruction. 
Their complete 3D shapes also provide coarse structural guidance for surfaces unseen in the source video.

As shown in~\cref{fig:method}, we use $\pi^3$~\cite{wang2025pi3} to estimate depth $D$ and the source camera trajectory $C_s$ from $S$.
The target camera trajectory $C_t$ is specified in the coordinate system of $C_s$.
An off-the-shelf MLLM then serves as a coding agent $\mathcal{A}$ that constructs the proxy scene $P$ in a scene description program. In particular, we adopt Three.js to describe $P$:
\begin{equation}
  P = \mathcal{A}(S, D, C_s, q),
  \label{eq:proxy}
\end{equation}
where $q$ is a prompt that specifies requirements for the scene structure and motion.
The prompt constrains the proxy to the primitives listed in~\cref{tab:proxy_primitives} and instructs the agent to reproduce object identity, layout, contact, and motion while omitting textures and fine geometry. 
To reduce trial and error during proxy refinement, we provide $D$ and $C_s$ as spatial references for object placement and scale.
The agent compares source-view renderings with the corresponding frames in $S$, then revises the proxy program to address discrepancies between them.
Proxy generation and refinement are fully automated without manual editing of the proxy scenes.
The closed primitives and complete floor and background layers of $P$ extend to regions unseen in $S$.

The resulting proxy approximates the structure and its motion in the source scene. 
Since this representation is defined by a program, it can also be edited to control the generation of unobserved regions.
We then render the proxy along the source and target camera trajectories:
\begin{equation}
  R_s = \mathcal{R}(P, C_s), \qquad R_t = \mathcal{R}(P, C_t),  
  \label{eq:render}
\end{equation}
where $\mathcal{R}$ denotes the rendering operation.

\subsection{Proxy-conditioned Video Generation}
\label{sec:method_video_generation}
The target proxy video provides scene structure and motion in the target views but lacks detailed appearance, so we additionally condition generation on $S$ to preserve source content. 
$R_s$ represents the source scene in proxy representation, providing a reference for associating $S$’s appearance and motion with this representation.
We retain a pretrained video generation model and finetune it with LoRA~\cite{hu2022lora} to use proxy conditions while preserving its capacity to generate target videos.
Given $S$, $R_s$, and $R_t$, we learn:
\begin{equation}
    p_{\theta}(T \mid S, R_s, R_t),
\end{equation}
where $p_{\theta}$ denotes the conditional distribution of the target video $T$, and $\theta$ denotes the trainable LoRA parameters.

The base model concatenates tokens from these inputs and the generation target into a single sequence. During training, we freeze the base model and update only the LoRA parameters added to its attention layers. We optimize the flow matching loss~\cite{lipman2023flowmatching} on target video tokens:
\begin{equation}
    \mathcal{L}
    =
    \left\|
        v_{\theta}(T_{\tau}, S, R_s, R_t, \tau) - V
    \right\|_2^2,
    \label{eq:velocity_loss}
\end{equation}
where $T_\tau$ is the noisy target latent at timestep $\tau$, $V$ is the target velocity, and $v_{\theta}$ denotes the predicted velocity for the target tokens.

\subsection{Proxy Dataset Construction}
To train ProxyCam, we construct a new dataset pairing source and target videos with their proxy videos.
We sample 418 scenes from MultiCamVideo~\cite{bai2025recammaster} and use nine source-target video pairs per scene.
From each pair, we extract three overlapping temporal clips, yielding 11,286 pairs.
For OpenVid~\cite{nan2024openvid}, we exclude static videos and randomly select 691 scenes, then construct source-target training pairs using the reprojection method in Vista4D~\cite{lin2026vista4d}.
Training clips from OpenVid and MultiCamVideo contain 56 frames at resolutions of $672\times384$ and $512\times512$, respectively.
Following the procedure in~\cref{sec:method_proxy_representation}, we leverage Opus 5.5 and GPT Sol 6.1 to generate an animated proxy from each source video, and then render it along the source and target camera trajectories.
Finally, the training dataset contains 11,977 samples, each containing the input videos $(S, R_s, R_t)$ and the target video $T$.
We apply this procedure to construct the evaluation datasets described in~\cref{sec:experimental_setup}.

\subsection{Implementation and Training Details}
\label{sec:implementation_details}
We select MiniMax H3~\cite{minimax2026h3} as the base model by adding LoRA~\cite{hu2022lora} adapters of rank 32 to its attention layers.
Only the LoRA parameters are optimized using AdamW~\cite{loshchilov2019adamw} with a learning rate of $10^{-4}$ and a batch size of 8 for 2,000 steps.
Training takes 15 hours on four H200 GPUs.

During inference, we perform 30 denoising steps, conditioning on $R_t$ only during the first 20 steps.
This design is intended to guide scene structure during early denoising, while reducing the influence of coarse primitives on appearance details, allowing later steps to refine appearance.

\begin{table}[t]
  \caption{\textbf{Primitive composition of the proxies.} The proxies consist of basic 3D primitives. Sph./ell.\ denotes spheres and ellipsoids, while "Other solid" includes cones, tori, and polyhedra.}
  \label{tab:proxy_primitives}
  \centering
  \footnotesize
  \setlength{\tabcolsep}{4pt}
  \begin{tabular}{@{}lrrrrrr@{}}
    \toprule
    Dataset & Box & Sph./ell. & Cylinder & Other solid & Planar & Free-form \\
    \midrule
    Train & 34.6$\%$ & 25.2$\%$ & 20.5$\%$ & 11.8$\%$ & 6.9$\%$ & 1.0$\%$ \\
    Test  & 32.3$\%$ & 33.8$\%$ & 24.2$\%$ &  2.9$\%$ & 6.4$\%$ & 0.4$\%$ \\
    \bottomrule
  \end{tabular}
\end{table}

\section{Experiments}
\label{sec:experiments}
\begin{figure*}[t]    
\centering    
\includegraphics[width=0.95\linewidth]{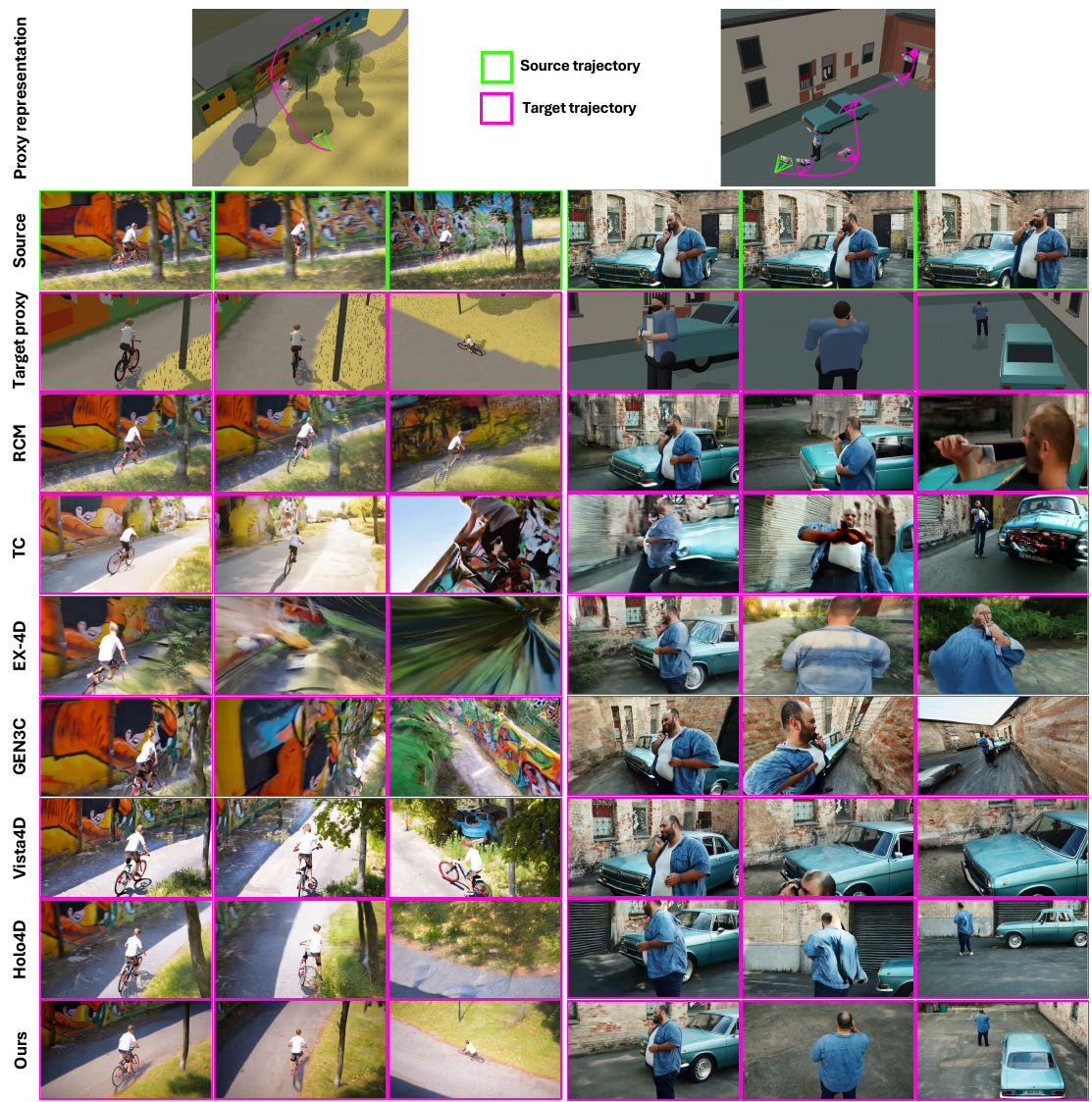}    
\caption{\textbf{Qualitative comparisons.} ProxyCam follows the target trajectories more accurately and preserves the source appearance and motion. For better visualization of the target trajectory, the tree in the left-upper proxy is rendered transparent. RCM and TC indicate ReCamMaster~\cite{bai2025recammaster} and TrajectoryCrafter~\cite{yu2025trajectorycrafter}. Best viewed in color.}    
\label{fig:qualitative}
\end{figure*}

\begin{table*}[t]
\centering
\caption{\textbf{Quantitative comparisons on DAVIS and Pexels.} ProxyCam achieves the lowest camera errors and delivers visual quality comparable to baselines. RPE-T and ATE: $\times 10$; RPE-R: degrees. \textbf{Bold} and \underline{underline} mark the best and second-best results, respectively.}
\label{tab:main_table}
\setlength{\tabcolsep}{4pt}
\resizebox{\textwidth}{!}{%
\begin{tabular}{l l ccc cccccc}
\toprule
\multirow{2}{*}{Method} & \multirow{2}{*}{Condition} & \multicolumn{3}{c}{Camera trajectory error} & \multicolumn{6}{c}{VBench} \\
\cmidrule(lr){3-5} \cmidrule(lr){6-11} 
& & RPE-R$\downarrow$ & RPE-T$\downarrow$ & ATE$\downarrow$ & Subject$\uparrow$ & Background$\uparrow$ & Smooth$\uparrow$ & Aesthetic$\uparrow$ & Imaging$\uparrow$ & Quality$\uparrow$ \\
\midrule
ReCamMaster~\cite{bai2025recammaster} & Camera pose & 2.800 & 0.244 & 1.178 & 0.832 & 0.888 & 0.970 & 0.494 & 0.565 & 76.01 \\
GEN3C~\cite{ren2025gen3c}& Point cloud & 1.850 & 0.155 & 0.809 & 0.796 & 0.873 & 0.960 & 0.489 & 0.624 & 74.62 \\
TrajectoryCrafter~\cite{yu2025trajectorycrafter}& Point cloud & 1.687 & 0.177 & 0.884 & 0.801 & 0.875 & 0.961 & 0.480 & 0.576 & 73.79 \\
EX-4D~\cite{hu2025ex4d}& Point cloud & 1.320 & 0.129 & 0.596 & 0.741 & 0.862 & 0.971 & 0.419 & 0.491 & 71.49 \\
Vista4D~\cite{lin2026vista4d}& Point cloud & 1.279 & 0.125 & 0.670 & \textbf{0.854} & \underline{0.901} & 0.972 & \underline{0.535} & \textbf{0.671} & \underline{78.73} \\
Holo4D~\cite{lan2026holo4d}& Point track & \underline{0.858} & \underline{0.094} & \underline{0.424} & \underline{0.848} & 0.899 & \underline{0.976} & 0.522 & 0.649 & 78.30 \\
\midrule
ProxyCam & Proxy & \textbf{0.446} & \textbf{0.054} & \textbf{0.199} & 0.837 & \textbf{0.904} & \textbf{0.979} & \textbf{0.542} & \underline{0.663} & \textbf{79.27} \\
\bottomrule
\end{tabular}%
}
\end{table*}

\begin{figure*}[t]
    \centering
    \includegraphics[width=\textwidth]{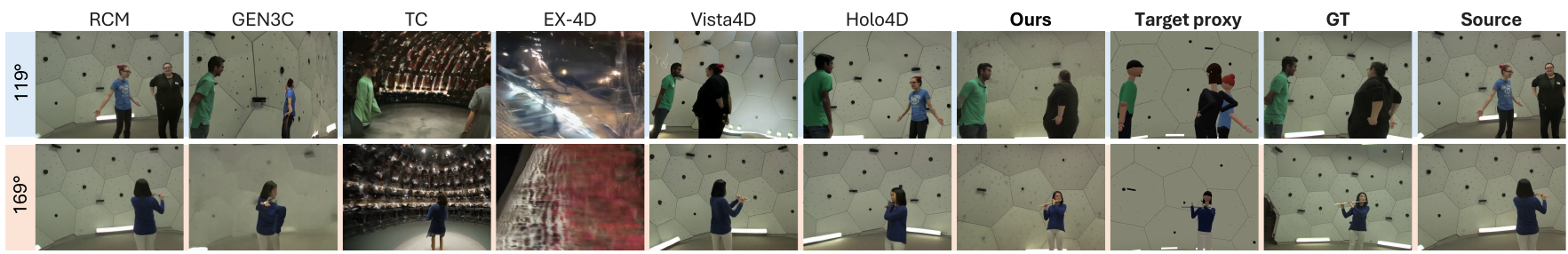}
        \caption{\textbf{Qualitative comparisons for novel-view synthesis on Panoptic Studio.} ProxyCam more closely matches the ground-truth in subject layout and appearance at $119^\circ$ and $169^\circ$ from the source view. RCM and TC indicate ReCamMaster~\cite{bai2025recammaster} and TrajectoryCrafter~\cite{yu2025trajectorycrafter}.}
    \label{fig:panoptic}
\end{figure*}

\subsection{Experimental Setup}
\label{sec:experimental_setup}
\noindent{\textbf{Benchmarks.}}
We select 24 scenes from the DAVIS~\cite{ponttuset2017davis} evaluation set and 38 scenes from Pexels~\cite{pexels2025}.
DAVIS clips are selected to contain at least 49 frames, while the Pexels selection follows Vista4D~\cite{lin2026vista4d}.
All source videos contain 49 frames at 24 fps with a resolution of $672\times384$.
For each scene, we construct the two target trajectories.
In total, we construct 124 pairs with diverse extreme-view camera trajectories.

For the novel-view synthesis evaluation, we select five scenes from Panoptic Studio~\cite{joo2019panoptic}, which provides ground-truth sequences from diverse viewpoints.
For each scene, we pair one source camera with five target cameras, yielding 25 source-target pairs that include extreme viewpoint changes.
The relative viewing angles are approximately $30^\circ$, $60^\circ$, $90^\circ$, $120^\circ-160^\circ$, and $180^\circ$.

\noindent{\textbf{Baselines.}}
We compare ProxyCam with the state-of-the-art methods, including ReCamMaster~\cite{bai2025recammaster}, GEN3C~\cite{ren2025gen3c}, EX-4D~\cite{hu2025ex4d}, TrajectoryCrafter~\cite{yu2025trajectorycrafter}, Vista4D~\cite{lin2026vista4d}, and Holo4D~\cite{lan2026holo4d}, following their official implementations and settings.
All methods take the source video at $672\times384$ and the target camera trajectory as inputs. 

\noindent{\textbf{Metrics.}}
We estimate camera trajectories from the generated videos using $\pi^3$~\cite{wang2025pi3} and evaluate them against the target trajectories.
Camera accuracy is measured by relative pose errors (RPE-R and RPE-T), and absolute trajectory error (ATE). 
For the visual fidelity, we assess visual quality using six metrics from VBench~\cite{huang2024vbench}: subject consistency, background consistency, motion smoothness, aesthetic quality, imaging quality, and overall quality.

For the novel-view synthesis, we measure PSNR, SSIM~\cite{wang2004ssim}, LPIPS~\cite{zhang2018unreasonable} for the visual quality on Panoptic Studio.
These metrics are evaluated only within human bounding boxes from projected ground truth 3D poses.
To assess subject location and pose, we use the RTMPose~\cite{jiang2023rtmpose} on both the generated and ground truth videos.
We report the human detection rate, position error, and percentage of correct keypoints (PCK).
For PCK, we use a distance threshold of 0.2 times the ground truth person height.

We evaluate 3D consistency using F-score and MEt3R~\cite{asim2025met3r}.
For F-score, we construct a reference point cloud using $\pi^3$ from the multi-view videos and camera parameters on Panoptic Studio.
We compute F-score using a distance threshold of 5 cm after fixing all cameras to the ground-truth poses.
F-score assesses geometric consistency within human regions between this reference and the reconstructed point cloud from the generated video.
MEt3R computes multi-view consistency through feature difference across geometrically aligned views. 

We compute it between the source and target frames at the same time step, using pixel correspondences obtained from the reference point cloud.

\subsection{Qualitative Evaluation}
\label{sec:qualitative_evaluation}
\begin{table*}[!t]
\centering
\caption{\textbf{Quantitative comparison for novel-view synthesis on Panoptic Studio.} 
Det. indicates the human detection rate and Pos.~err. indicates the human position error.
\textbf{Bold} and \underline{underline} mark the best and second-best results, respectively.}
\setlength{\tabcolsep}{2pt}
\fontsize{9}{12}\selectfont
\begin{tabular*}{\textwidth}{@{\extracolsep{\fill}}l ccc ccc ccc@{}}
\toprule
& \multicolumn{3}{c}{Visual quality} & \multicolumn{3}{c}{Human position / motion} & \multicolumn{3}{c}{3D consistency} \\
\cmidrule(lr){2-4}\cmidrule(lr){5-7}\cmidrule(lr){8-10}
Method & PSNR$\uparrow$ & SSIM$\uparrow$ & LPIPS$\downarrow$ & Det.$\uparrow$ & Pos. err.$\downarrow$ & PCK$\uparrow$ & F-score$\uparrow$ & F-score$_{>90^\circ}$$\uparrow$ & MEt3R$\downarrow$ \\
\midrule

ReCamMaster~\cite{bai2025recammaster}      & 13.01 & 0.434 & 0.595 & 0.723 & 0.265 & 0.672 & 0.210 & 0.085 & 0.624 \\
GEN3C~\cite{ren2025gen3c}            & 13.99 & 0.449 & 0.526 & 0.743 & 0.178 & 0.733 & 0.305 & 0.182 & 0.603 \\
TrajectoryCrafter~\cite{yu2025trajectorycrafter}& 13.01 & 0.327 & 0.603 & 0.731 & 0.174 & 0.653 & 0.411 & 0.270 & 0.691 \\
EX-4D~\cite{hu2025ex4d}            & 10.94 & 0.286 & 0.716 & 0.471 & 0.181 & 0.587 & 0.258 & 0.091 & 0.741 \\
Vista4D~\cite{lin2026vista4d}          & 13.48 & 0.410 & 0.527 & \underline{0.871} & 0.174 & 0.726 & \underline{0.442} & \underline{0.286} & \underline{0.522} \\
Holo4D~\cite{lan2026holo4d}           & \underline{14.06} & 0.441 & \underline{0.514} & 0.839 & \underline{0.149} & \underline{0.804} & 0.439 & 0.260 & 0.544 \\
\midrule
ProxyCam             & \textbf{15.85} & \textbf{0.497} & \textbf{0.423} & \textbf{0.964} & \textbf{0.085} & \textbf{0.888} & \textbf{0.629} & \textbf{0.500} & \textbf{0.495} \\
\bottomrule
\end{tabular*}
\label{tab:panoptic}
\end{table*}
\begin{table*}[t]
    \centering
    \caption{\textbf{Effect of proxy simplification on DAVIS.} Each ProxyCam variant is trained on the proxy type. Structural: multiple primitives per object; Simplified: a single primitive per object; Monochrome: primitives colored gray. RPE-T and ATE: $\times 10$; RPE-R: degrees. \textbf{Bold} and \underline{underline} mark the best and second-best results, respectively.}
    \label{tab:proxy_simplification}
    \setlength{\tabcolsep}{2pt}
{\fontsize{9}{12}\selectfont%
    \begin{tabular*}{\textwidth}{@{\extracolsep{\fill}}lccccccccc@{}}
        \toprule
        & \multicolumn{3}{c}{Camera trajectory error} & \multicolumn{6}{c}{VBench} \\
        \cmidrule(lr){2-4} \cmidrule(lr){5-10}
        Proxy type & RPE-R$\downarrow$ & RPE-T$\downarrow$ & ATE$\downarrow$
          & Subject$\uparrow$ & Background$\uparrow$ & Smooth$\uparrow$
          & Aesthetic$\uparrow$ & Imaging$\uparrow$ & Quality$\uparrow$ \\
        \midrule
        \textit{Simplified, Monochrome} & 1.202 & 0.107 & 0.479
          & 0.841 & 0.912 & \textbf{0.975} & 0.484 & 0.600 & 77.61 \\
        \textit{Structural, Monochrome} & 0.907 & \underline{0.087} & \underline{0.399}
          & \underline{0.850} & \underline{0.916} & \underline{0.974} & \textbf{0.494} & 0.610 & \underline{77.98} \\
        \textit{Simplified}             & \underline{0.797} & 0.111 & 0.456
          & \textbf{0.856} & \textbf{0.918} & \underline{0.974} & \underline{0.491} & \textbf{0.622} & \textbf{78.31} \\
        \textit{Structural} (ProxyCam)      & \textbf{0.643} & \textbf{0.086} & \textbf{0.338}
          & 0.845 & 0.915 & \textbf{0.975} & \underline{0.491} & \underline{0.615} & 77.96 \\
          \midrule
          \midrule
Holo4D~\cite{lan2026holo4d}    & 0.952 & 0.146 & 0.578 & 0.845 & 0.900 & 0.972 & 0.486 & 0.602 & 76.60 \\
        \bottomrule
    \end{tabular*}%
}
\end{table*}

\cref{fig:qualitative} compares ProxyCam to other methods on two camera trajectories far from the source view.
In the left example, the target camera moves around a moving cyclist and rises to an overhead view.
In the right example, the target camera orbits a person beside a car, then moves farther away. 

Our method faithfully follows both trajectories while preserving the source appearance.
The subject's position and appearance remain consistent with the source video, and the newly revealed regions seamlessly integrate with the scene.
Note that the target viewpoint of ProxyCam closely resembles that of the target proxy video. 
All competitors struggle with these extreme trajectories.
Even state-of-the-art methods such as Vista4D and Holo4D struggle to follow the intended camera trajectories.
They either stop short of the intended viewpoint or cause the subject to disappear.

We further compare novel-view synthesis results on Panoptic Studio in~\cref{fig:panoptic}, which provides ground-truth videos from extreme viewpoints.
ProxyCam more accurately reproduces the spatial arrangement and appearance of the subjects at the target viewpoint.
All baselines fail to reproduce the subjects’ relative positions and orientations.
These visual comparisons support the effectiveness of our method under extreme viewpoint changes.

\subsection{Quantitative Evaluation}
\label{sec:comparisons}

\noindent{\textbf{Main results.}}
As shown in~\cref{tab:main_table}, ProxyCam achieves the lowest camera trajectory errors across all three metrics on DAVIS and Pexels.
Compared with the state-of-the-art Holo4D, ProxyCam significantly reduces RPE-R, RPE-T, and ATE by 48.0\%, 42.6\%, and 53.1\%, respectively. 
ProxyCam outperforms methods using other conditioning signals in camera accuracy while maintaining competitive visual quality. 
These results suggest that proxies composed of basic 3D primitives provide effective structural and motion guidance without detailed scene reconstruction.

\noindent{\textbf{Novel-view synthesis.}}
We evaluate target-view synthesis on Panoptic Studio using synchronized ground-truth.
As shown in~\cref{tab:panoptic}, ProxyCam outperforms all baselines in PSNR, SSIM and LPIPS within human bounding boxes. 
It also achieves the highest detection rate and PCK, and the lowest position error, reflecting fewer missing subjects and more accurate subject location than baselines.
For 3D consistency, ProxyCam achieves the best results across all consistency metrics.
The F-score gap between ProxyCam and Vista4D becomes larger for large viewpoint changes above $90^\circ$.
These results support that the target proxy serves as a rough spatial reference at extreme viewpoints.

\subsection{Analysis of Proxy Representation}
\noindent{\textbf{Proxy Simplification.}}
\label{sec:proxy_simplification}
We examine how the proxy geometry and color affect the camera control and the visual quality. We consider two levels of geometric detail, each with and without color.
\textit{Structural} represents coarse object structure and motion with basic 3D primitives.
\textit{Simplified} replaces each object with a single primitive, which keeps the object position but removes its detailed shape and articulated motion.
The primitive follows the original translation of the object, while its orientation is fixed to the first frame.
\textit{Monochrome} colors all primitives gray.
We apply it to both Structural and Simplified, resulting in four variants.
For each variant, we construct the training and test datasets. 

\begin{figure}[t]
\centering
\includegraphics[width=1\linewidth]{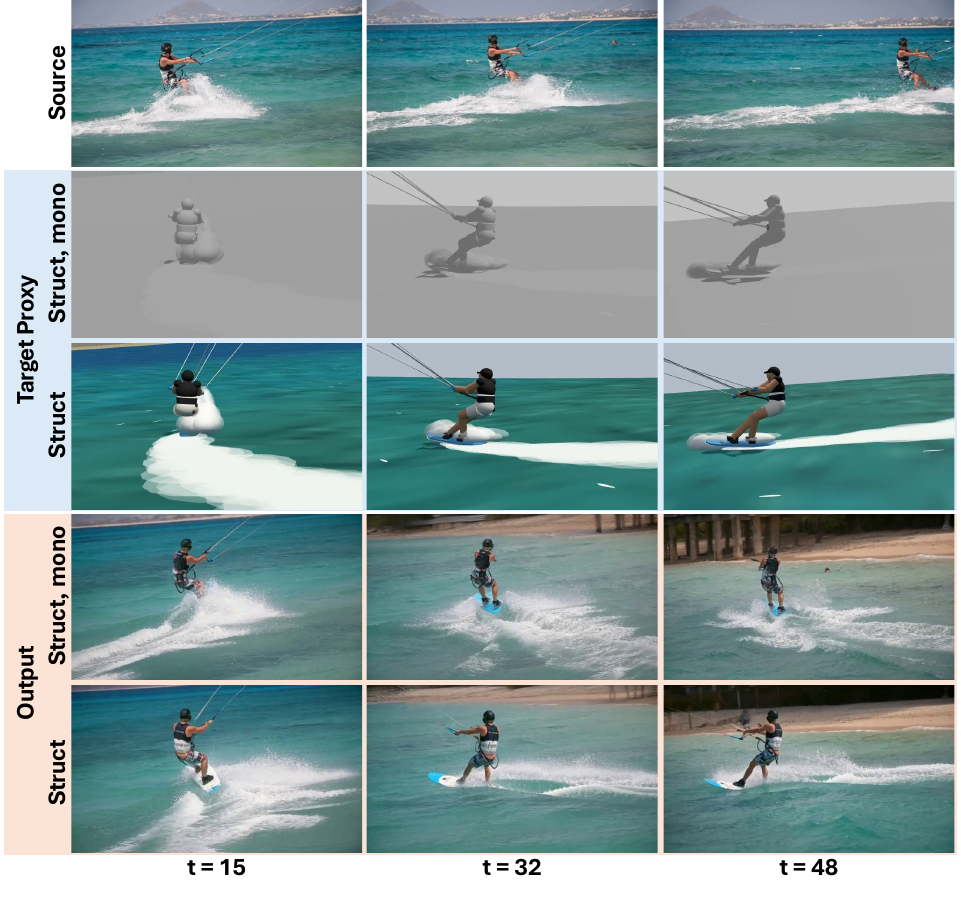}
\caption{\textbf{Effect of proxy color on camera control.} The monochrome variant follows the target  rotation less accurately. Struct and mono denote \textit{Structural} and \textit{Monochrome}, respectively.}
\label{fig:proxy_simplification}
\end{figure}

As shown in Table 4, \textit{Simplified} yields higher rotation and translation errors than \textit{Structural} both with and without color. Applying \textit{Monochrome} to either \textit{Structural} or \textit{Simplified} increases rotation error, while translation errors are less affected.
(\textit{Simplified, Monochrome}) shows the same pattern compared with \textit{Simplified}.
This suggests that proxy detail contributes to camera accuracy, whereas color mainly affects rotation accuracy.
In \textit{Monochrome} variants, the foreground and background share the same gray color and become less distinguishable.
Along an orbit, camera rotation is reflected mainly in the changing appearance of the object, and the gray proxy weakens this cue, as shown in~\cref{fig:proxy_simplification}. 

Visual quality is less affected across the four variants.
\textit{Simplified} achieves VBench scores comparable to \textit{Structural} despite its higher camera errors.
These results suggest that coarse proxies can guide camera motion and layout without substantially affecting visual quality.

\begin{table}[t]
    \centering
    \caption{\textbf{Effect of proxy perturbation on DAVIS.} Translation percentages are relative to the distance between the object and camera. RPE-T and ATE: $\times 10$; RPE-R: degrees.}
    \label{tab:proxy_perturbation}
    \setlength{\tabcolsep}{2pt}
    \resizebox{\linewidth}{!}{%
    \begin{tabular}{l ccc cc}
    \toprule
     & \multicolumn{3}{c}{Camera trajectory error} & \multicolumn{2}{c}{VBench} \\
    \cmidrule(lr){2-4}\cmidrule(lr){5-6}
    Perturbation & RPE-R$\downarrow$ & RPE-T$\downarrow$ & ATE$\downarrow$ & Subject$\uparrow$ & Aesthetic$\uparrow$ \\
    \midrule
    ProxyCam & 0.497 & 0.047 & 0.176 & 0.818 & 0.470 \\
    \midrule
    Translation 5\%      & 0.485 & 0.048 & 0.175 & 0.815 & 0.475 \\
    Translation 10\%     & 0.493 & 0.049 & 0.203 & 0.815 & 0.464 \\
    Translation 20\%     & 0.579 & 0.050 & 0.244 & 0.809 & 0.453 \\
    \midrule
    Rotation $45^\circ$  & 0.506 & 0.053 & 0.220 & 0.817 & 0.470 \\
    Rotation $90^\circ$  & 0.531 & 0.053 & 0.225 & 0.806 & 0.465 \\
    Rotation $135^\circ$ & 0.589 & 0.053 & 0.248 & 0.813 & 0.463 \\
    \midrule
    Scale $\times 0.6$   & 0.540 & 0.052 & 0.236 & 0.804 & 0.467 \\
    Scale $\times 0.8$   & 0.464 & 0.048 & 0.205 & 0.813 & 0.471 \\
    Scale $\times 1.25$  & 0.507 & 0.049 & 0.199 & 0.828 & 0.473 \\
    Scale $\times 1.5$   & 0.564 & 0.056 & 0.232 & 0.825 & 0.468 \\
    \midrule
    \midrule
    Holo4D~\cite{lan2026holo4d} & 0.660 & 0.059 & 0.309 & 0.811 & 0.458 \\
    \bottomrule
    \end{tabular}}
\end{table}
\begin{figure}[!t]
\centering
\includegraphics[width=1\linewidth]{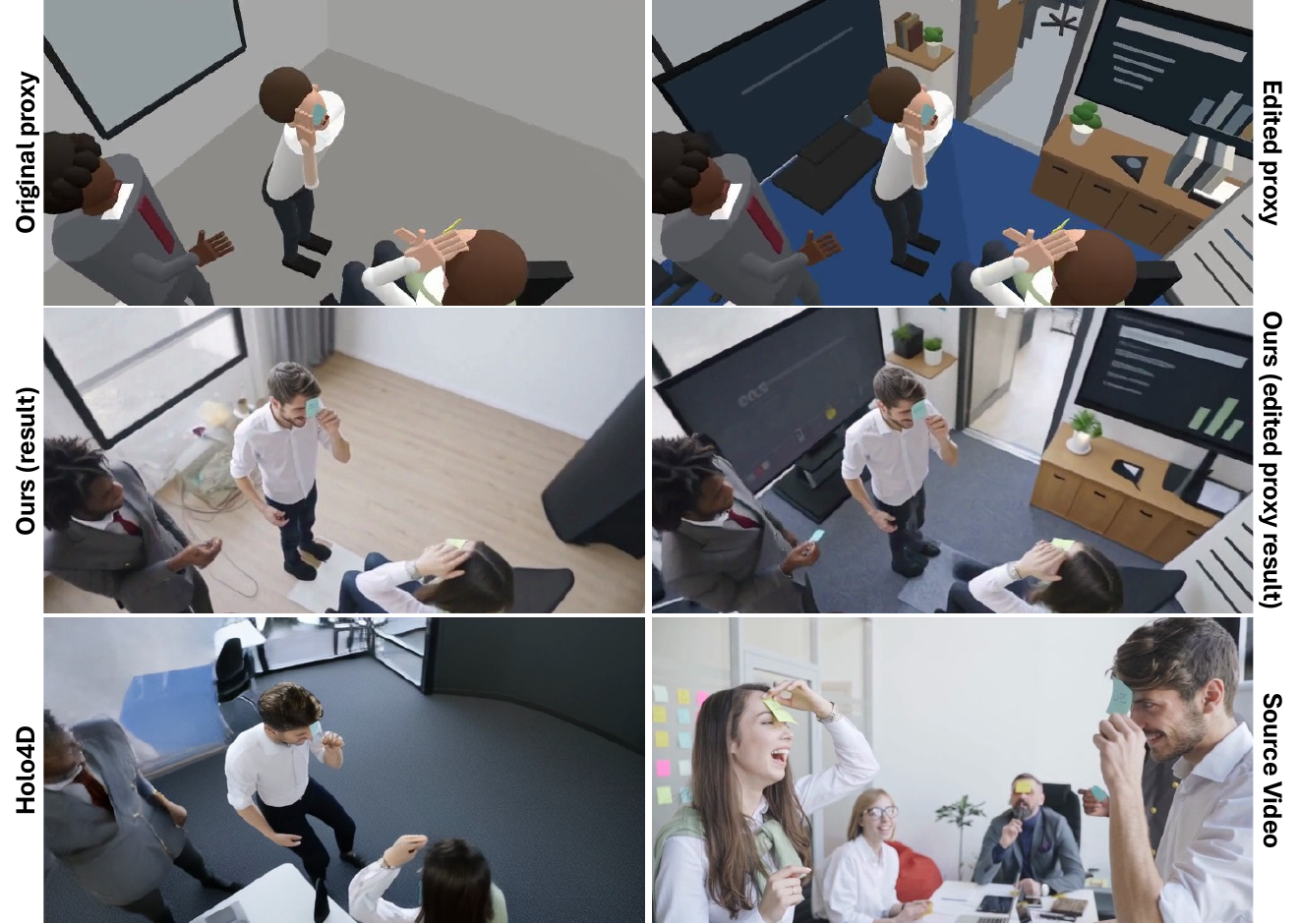}
\caption{\textbf{Semantic scene completion.} 
Unseen regions are edited by adding objects to the proxy. Holo4D is shown for reference.}
\label{fig:scene_editing}
\end{figure}

\begin{table}[!t]
\centering
\caption{\textbf{Effect of input conditions on DAVIS.} Each ProxyCam variant is trained with different inputs. Point cloud: the target-view condition is a point-cloud render. w/o $R_s$: the source-view proxy render is removed from ProxyCam. Holo4D is included as a reference baseline. RPE-T and ATE: $\times10$; RPE-R: degrees. \textbf{Bold} and \underline{underline} mark the best and second-best results, respectively.}
\label{tab:ablation_condition}
\fontsize{9}{12}\selectfont
\renewcommand{\arraystretch}{1}
\setlength{\tabcolsep}{2pt}
\begin{tabular*}{\columnwidth}{@{\extracolsep{\fill}}lccc cc@{}}
\toprule
& \multicolumn{3}{c}{Camera trajectory error} & \multicolumn{2}{c}{VBench} \\
\cmidrule(lr){2-4}\cmidrule(lr){5-6}
Condition & RPE-R$\downarrow$ & RPE-T$\downarrow$ & ATE$\downarrow$ & Subject$\uparrow$ & Aesthetic$\uparrow$ \\
\midrule
Point cloud & 1.039 & 0.161 & 0.560 & \textbf{0.861} & \textbf{0.495} \\
w/o $R_s$ & \underline{0.943} & \underline{0.098} & \underline{0.428} & 0.833 & \underline{0.491} \\
ProxyCam & \textbf{0.643} & \textbf{0.086} & \textbf{0.338} & \underline{0.845} & \underline{0.491} \\
\midrule\midrule
Holo4D~\cite{lan2026holo4d} & 0.952 & 0.146 & 0.578 & 0.845 & 0.486 \\
\bottomrule
\end{tabular*}
\end{table}

\noindent{\textbf{Proxy Perturbation.}}
\label{sec:proxy_perturb}
Coarse proxies constructed from monocular videos can contain errors in object position, orientation, and scale.
To evaluate their effects, we apply perturbations to the proxies in 12 scenes from DAVIS, yielding 120 perturbed proxies.
We translate the object by 5-20\% of its distance to the camera, rotate it by 45-135$^\circ$, and scale it by factors of 0.6-1.5.
Although perturbations generally increase camera errors relative to the original proxies, ProxyCam maintains higher camera accuracy than Holo4D.
Subject consistency and aesthetic quality also remain close to those obtained with the original proxies.
These results indicate that ProxyCam tolerates the tested proxy inaccuracies while retaining its advantage in camera control.

\noindent\textbf{{Semantic Scene Completion.}}
\label{sec:scene_editing}
Extreme viewpoint changes reveal regions unseen in the source video, which the video model fills with visually plausible but potentially semantically inconsistent content.
Our programmatic proxy allows us to {\em complete the scene with additional coarse primitives}.
We can use an MLLM to populate these unseen regions with semantically meaningful proxy objects, guiding the video model to generate content consistent with the scene.

In~\cref{fig:scene_editing}, camera rotation reveals unseen space in a meeting room.
We edit the proxy by prompting the MLLM to add objects likely to appear in a meeting room.
The generated video contains objects such as a TV and a cabinet.
Our proxy approach offers an effective means of separating semantic scene planning from detailed appearance synthesis. 
The MLLM specifies appropriate objects through coarse layout and shapes, while the video model generates their detailed appearance using its learned prior.

\subsection{Analysis of Input Conditions}
\label{sec:x_input_conditions}
We examine the effects of the target-view representation and the source proxy video.
We finetune the backbone with LoRA~\cite{hu2022lora} using the source video and target-view point cloud renders as inputs.
The point clouds are reconstructed from the source video using $\pi^3$ and rendered along the target camera trajectory.
We replace the target proxy video with point cloud renders and omit the source proxy video.
All training and inference settings are identical to ProxyCam except for the input conditions.
As shown in~\cref{tab:ablation_condition}, ProxyCam achieves lower camera trajectory errors.
These results demonstrate that the proxy representation improves camera control with the same backbone.

We further investigate the effect of the source proxy video by comparing ProxyCam with the variant without $R_s$.
For a fair comparison, we finetune a ProxyCam variant without $R_s$ and maintain the training configuration.
As shown in~\cref{tab:ablation_condition}, removing $R_s$ increases all three camera trajectory errors.
The source proxy video shares the source viewpoint with $S$ and the proxy representation with $R_t$.
These results support the interpretation that the source proxy video provides an intermediate reference for aligning source appearance and motion with the proxy representation, improving camera control. 
\section{Conclusion}
\label{sec:conclusion}

We presented ProxyCam, a video reshooting framework using a proxy representation for extreme viewpoint changes.
The proxy representation provides structural guidance for the geometric layout under extreme viewpoint changes and for regions unseen in the source video.
An off-the-shelf MLLM constructs the proxy consisting of simple 3D primitives.
We render it along the source and target camera trajectories and build a proxy dataset for training and evaluation.
The source and proxy videos condition a video diffusion model.
Experiments show that ProxyCam follows target trajectories more accurately than existing methods with comparable visual quality.
Further analysis examines the effects of proxy simplification and perturbations on camera control and visual quality.
We also demonstrate semantic scene completion of unseen regions via proxy edits.

\noindent{\textbf{Limitation.}} 
Proxy construction introduces additional preprocessing time due to scene generation by an MLLM.
Reducing the overhead is a direction for future work.

{
    \small
    \bibliographystyle{ieeenat_fullname}
    \bibliography{main}

\begin{thebibliography}{39}
\providecommand{\natexlab}[1]{#1}
\providecommand{\url}[1]{\texttt{#1}}
\expandafter\ifx\csname urlstyle\endcsname\relax
  \providecommand{\doi}[1]{doi: #1}\else
  \providecommand{\doi}{doi: \begingroup \urlstyle{rm}\Url}\fi

\bibitem[Asim et~al.(2025)Asim, Wewer, Wimmer, Schiele, and Lenssen]{asim2025met3r}
Mohammad Asim, Christopher Wewer, Thomas Wimmer, Bernt Schiele, and Jan~Eric Lenssen.
\newblock {MEt3R: Measuring Multi-View Consistency in Generated Images}.
\newblock In \emph{CVPR}, 2025.

\bibitem[Bai et~al.(2025)Bai, Xia, Fu, Wang, Mu, Cao, Liu, Hu, Bai, Wan, and Zhang]{bai2025recammaster}
Jianhong Bai, Menghan Xia, Xiao Fu, Xintao Wang, Lianrui Mu, Jinwen Cao, Zuozhu Liu, Haoji Hu, Xiang Bai, Pengfei Wan, and Di Zhang.
\newblock {ReCamMaster: Camera-Controlled Generative Rendering from A Single Video}.
\newblock In \emph{ICCV}, 2025.

\bibitem[Bhat et~al.(2026)Bhat, Mitra, and Sunkavalli]{bhat2026loosecontrolvideo}
Shariq~Farooq Bhat, Niloy~J. Mitra, and Kalyan Sunkavalli.
\newblock {LooseControlVideo: Directorial Video Control using Spatial Blocking}.
\newblock In \emph{ECCV}, 2026.

\bibitem[Cao et~al.(2026)Cao, Zhang, Tian, Wu, Li, Wang, Yu, and Liu]{cao2026freeorbit4d}
Wei Cao, Hao Zhang, Fengrui Tian, Yulun Wu, Yingying Li, Shenlong Wang, Ning Yu, and Yaoyao Liu.
\newblock {FreeOrbit4D: Training-Free Arbitrary Camera Redirection for Monocular Videos via Foreground-Complete 4D Reconstruction}.
\newblock In \emph{SIGGRAPH}, 2026.

\bibitem[Chen et~al.(2025{\natexlab{a}})Chen, Men, Yao, Cui, and Bo]{chen2025perceptionascontrol}
Yingjie Chen, Yifang Men, Yuan Yao, Miaomiao Cui, and Liefeng Bo.
\newblock {Perception-as-Control: Fine-grained Controllable Image Animation with 3D-aware Motion Representation}.
\newblock In \emph{ICCV}, 2025{\natexlab{a}}.

\bibitem[Chen et~al.(2025{\natexlab{b}})Chen, Ye, Fan, Chen, Zhang, Liu, Wang, Zhang, and Liu]{chen2025postcam}
Yipeng Chen, Zhichao Ye, Zhenzhou Fan, Xinyu Chen, Xiaoyu Zhang, Jialin Liu, Nan Wang, Guofeng Zhang, and Haomin Liu.
\newblock {PostCam: Camera-Controllable Novel-View Video Generation with Query-Shared Cross-Attention}.
\newblock \emph{arXiv preprint arXiv:2511.17185}, 2025{\natexlab{b}}.

\bibitem[Chen et~al.(2026)Chen, Lin, and Zhang]{chen2026codeworldmodel}
Yiwen Chen, Guosheng Lin, and Chi Zhang.
\newblock {Code World Model: Coding Agent as World Brain}.
\newblock \emph{arXiv preprint arXiv:2608.25927}, 2026.

\bibitem[Fu et~al.(2026)Fu, Tang, Shi, Liu, Gu, Liu, Lin, and Lin]{fu2026plenoptic}
Xiao Fu, Shitao Tang, Min Shi, Xian Liu, Jinwei Gu, Ming-Yu Liu, Dahua Lin, and Chen-Hsuan Lin.
\newblock {Plenoptic Video Generation}.
\newblock In \emph{CVPR}, 2026.

\bibitem[Gu et~al.(2025)Gu, Yan, Lu, Li, Dou, Si, Dong, Liu, Lin, Liu, Wang, and Liu]{gu2025diffusionasshader}
Zekai Gu, Rui Yan, Jiahao Lu, Peng Li, Zhiyang Dou, Chenyang Si, Zhen Dong, Qifeng Liu, Cheng Lin, Ziwei Liu, Wenping Wang, and Yuan Liu.
\newblock {Diffusion as Shader: 3D-aware Video Diffusion for Versatile Video Generation Control}.
\newblock In \emph{SIGGRAPH}, 2025.

\bibitem[Hoorick et~al.(2024)Hoorick, Wu, Ozguroglu, Sargent, Liu, Tokmakov, Dave, Zheng, and Vondrick]{hoorick2024gcd}
Basile~Van Hoorick, Rundi Wu, Ege Ozguroglu, Kyle Sargent, Ruoshi Liu, Pavel Tokmakov, Achal Dave, Changxi Zheng, and Carl Vondrick.
\newblock {Generative Camera Dolly: Extreme Monocular Dynamic Novel View Synthesis}.
\newblock In \emph{ECCV}, 2024.

\bibitem[Hoorick et~al.(2026)Hoorick, Chen, Iwase, Tokmakov, Irshad, Vasiljevic, Gupta, Cheng, Zakharov, and Guizilini]{hoorick2026anyview}
Basile~Van Hoorick, Dian Chen, Shun Iwase, Pavel Tokmakov, Muhammad~Zubair Irshad, Igor Vasiljevic, Swati Gupta, Fangzhou Cheng, Sergey Zakharov, and Vitor~Campagnolo Guizilini.
\newblock {AnyView: Synthesizing Any Novel View in Dynamic Scenes}.
\newblock In \emph{ECCV}, 2026.

\bibitem[Hu et~al.(2022)Hu, Shen, Wallis, Allen-Zhu, Li, Wang, Wang, and Chen]{hu2022lora}
Edward~J. Hu, Yelong Shen, Phillip Wallis, Zeyuan Allen-Zhu, Yuanzhi Li, Shean Wang, Lu Wang, and Weizhu Chen.
\newblock {LoRA: Low-Rank Adaptation of Large Language Models}.
\newblock In \emph{ICLR}, 2022.

\bibitem[Hu et~al.(2025)Hu, Peng, Liu, and Ma]{hu2025ex4d}
Tao Hu, Haoyang Peng, Xiao Liu, and Yuewen Ma.
\newblock {EX-4D: EXtreme Viewpoint 4D Video Synthesis via Depth Watertight Mesh}.
\newblock \emph{arXiv preprint arXiv:2506.05554}, 2025.

\bibitem[Huang et~al.(2024)Huang, He, Yu, Zhang, Si, Jiang, Zhang, Wu, Jin, Chanpaisit, Wang, Chen, Wang, Lin, Qiao, and Liu]{huang2024vbench}
Ziqi Huang, Yinan He, Jiashuo Yu, Fan Zhang, Chenyang Si, Yuming Jiang, Yuanhan Zhang, Tianxing Wu, Qingyang Jin, Nattapol Chanpaisit, Yaohui Wang, Xinyuan Chen, Limin Wang, Dahua Lin, Yu Qiao, and Ziwei Liu.
\newblock {VBench: Comprehensive Benchmark Suite for Video Generative Models}.
\newblock In \emph{CVPR}, 2024.

\bibitem[Jeong et~al.(2025)Jeong, Lee, and Ye]{jeong2025reangleavideo}
Hyeonho Jeong, Suhyeon Lee, and Jong~Chul Ye.
\newblock {Reangle-A-Video: 4D Video Generation as Video-to-Video Translation}.
\newblock In \emph{ICCV}, 2025.

\bibitem[Jiang et~al.(2023)Jiang, Lu, Zhang, Ma, Han, Lyu, Li, and Chen]{jiang2023rtmpose}
Tao Jiang, Peng Lu, Li Zhang, Ningsheng Ma, Rui Han, Chengqi Lyu, Yining Li, and Kai Chen.
\newblock {RTMPose: Real-Time Multi-Person Pose Estimation based on MMPose}.
\newblock \emph{arXiv preprint arXiv:2303.07399}, 2023.

\bibitem[Joo et~al.(2019)Joo, Simon, Li, Liu, Tan, Gui, Banerjee, Godisart, Nabbe, Matthews, Kanade, Nobuhara, and Sheikh]{joo2019panoptic}
Hanbyul Joo, Tomas Simon, Xulong Li, Hao Liu, Lei Tan, Lin Gui, Sean Banerjee, Timothy Godisart, Bart Nabbe, Iain Matthews, Takeo Kanade, Shohei Nobuhara, and Yaser Sheikh.
\newblock {Panoptic Studio: A Massively Multiview System for Social Interaction Capture}.
\newblock \emph{IEEE TPAMI}, 2019.

\bibitem[Lan et~al.(2026)Lan, Jiang, Namekata, Pan, Zheng, and Vedaldi]{lan2026holo4d}
Yushi Lan, Zeren Jiang, Koichi Namekata, Xingang Pan, Chuanxia Zheng, and Andrea Vedaldi.
\newblock {Holo4D: Holistic 4D Reconstruction as Geometric Control for Video Diffusion}.
\newblock In \emph{NeurIPS}, 2026.

\bibitem[Li et~al.(2026)Li, Zeng, Cheng, Zhu, Wang, Wang, Meng, Ouyang, Wang, Yu, Wang, Zhang, Shen, and Lin]{li2026cameraanything}
Yixuan Li, Yanhong Zeng, Ka~Leong Cheng, Jiayi Zhu, Hanlin Wang, Wen Wang, Yihao Meng, Hao Ouyang, Qiuyu Wang, Yue Yu, ZiDong Wang, Yiyuan Zhang, Yujun Shen, and Dahua Lin.
\newblock {CameraAnything: Refilming Videos with Arbitrary Camera Control}.
\newblock In \emph{ECCV}, 2026.

\bibitem[Liang et~al.(2026)Liang, Zhang, Qian, Chen, and Wan]{liang2026codevideomodel}
Zhiyang Liang, Jiawei Zhang, Guocheng Qian, Dongdong Chen, and Ziyu Wan.
\newblock {Code Video Model}.
\newblock Technical report. \url{https://code-video-model.github.io/tech_report.pdf}, 2026.

\bibitem[Lin et~al.(2026)Lin, Liu, Salamanca, Kant, Burgert, Xu, Namekata, Zhao, Zhou, Goldblum, Debevec, and Yu]{lin2026vista4d}
Kuan~Heng Lin, Zhizheng Liu, Pablo Salamanca, Yash Kant, Ryan Burgert, Yuancheng Xu, Koichi Namekata, Yiwei Zhao, Bolei Zhou, Micah Goldblum, Paul Debevec, and Ning Yu.
\newblock {Vista4D: Video Reshooting with 4D Point Clouds}.
\newblock In \emph{CVPR}, 2026.

\bibitem[Lipman et~al.(2023)Lipman, Chen, Ben-Hamu, Nickel, and Le]{lipman2023flowmatching}
Yaron Lipman, Ricky T.~Q. Chen, Heli Ben-Hamu, Maximilian Nickel, and Matt Le.
\newblock {Flow Matching for Generative Modeling}.
\newblock In \emph{ICLR}, 2023.

\bibitem[Loshchilov and Hutter(2019)]{loshchilov2019adamw}
Ilya Loshchilov and Frank Hutter.
\newblock {Decoupled Weight Decay Regularization}.
\newblock In \emph{ICLR}, 2019.

\bibitem[{MiniMax}(2026)]{minimax2026h3}
{MiniMax}.
\newblock {MiniMax-H3}.
\newblock \url{https://huggingface.co/MiniMaxAI/MiniMax-H3}, 2026.

\bibitem[Nan et~al.(2025)Nan, Xie, Zhou, Fan, Yang, Chen, Li, Yang, and Tai]{nan2024openvid}
Kepan Nan, Rui Xie, Penghao Zhou, Tiehan Fan, Zhenheng Yang, Zhijie Chen, Xiang Li, Jian Yang, and Ying Tai.
\newblock {OpenVid-1M: A Large-Scale High-Quality Dataset for Text-to-video Generation}.
\newblock In \emph{ICLR}, 2025.

\bibitem[Park et~al.(2026)Park, Kim, Chung, and Ye]{park2026redirector}
Byeongjun Park, Byung-Hoon Kim, Hyungjin Chung, and Jong~Chul Ye.
\newblock {ReDirector: Creating Any-Length Video Retakes with Rotary Camera Encoding}.
\newblock In \emph{CVPR}, 2026.

\bibitem[{Pexels}(2025)]{pexels2025}
{Pexels}.
\newblock {Pexels: Free Stock Photos \& Videos}.
\newblock \url{https://www.pexels.com/}, 2025.

\bibitem[Pont-Tuset et~al.(2017)Pont-Tuset, Perazzi, Caelles, Arbel{\'{a}}ez, Sorkine-Hornung, and Gool]{ponttuset2017davis}
Jordi Pont-Tuset, Federico Perazzi, Sergi Caelles, Pablo Arbel{\'{a}}ez, Alex Sorkine-Hornung, and Luc~Van Gool.
\newblock {The 2017 DAVIS Challenge on Video Object Segmentation}.
\newblock \emph{arXiv preprint arXiv:1704.00675}, 2017.

\bibitem[Ren et~al.(2025)Ren, Shen, Huang, Ling, Lu, Nimier-David, M{\"{u}}ller, Keller, Fidler, and Gao]{ren2025gen3c}
Xuanchi Ren, Tianchang Shen, Jiahui Huang, Huan Ling, Yifan Lu, Merlin Nimier-David, Thomas M{\"{u}}ller, Alexander Keller, Sanja Fidler, and Jun Gao.
\newblock {GEN3C: 3D-Informed World-Consistent Video Generation with Precise Camera Control}.
\newblock In \emph{CVPR}, 2025.

\bibitem[Wang et~al.(2026)Wang, Zhou, Zhu, Chang, Zhou, Li, Chen, Pang, Shen, and He]{wang2025pi3}
Yifan Wang, Jianjun Zhou, Haoyi Zhu, Wenzheng Chang, Yang Zhou, Zizun Li, Junyi Chen, Jiangmiao Pang, Chunhua Shen, and Tong He.
\newblock {$\pi^3$: Permutation-Equivariant Visual Geometry Learning}.
\newblock In \emph{ICLR}, 2026.

\bibitem[Wang et~al.(2004)Wang, Bovik, Sheikh, and Simoncelli]{wang2004ssim}
Zhou Wang, Alan~C. Bovik, Hamid~R. Sheikh, and Eero~P. Simoncelli.
\newblock {Image Quality Assessment: From Error Visibility to Structural Similarity}.
\newblock \emph{IEEE TIP}, 2004.

\bibitem[Wizadwongsa et~al.(2026)Wizadwongsa, Nam, Suwajanakorn, and Park]{wizadwongsa2026sierpinskicam}
Suttisak Wizadwongsa, Hyelin Nam, Supasorn Suwajanakorn, and Jeong~Joon Park.
\newblock {SierpinskiCam: Camera-Controlled Video Retaking with Sierpinski Triangle Pattern Cues}.
\newblock In \emph{NeurIPS}, 2026.

\bibitem[Xing et~al.(2025)Xing, Mai, Ham, Huang, Mahapatra, Fu, Wong, and Liu]{xing2025motioncanvas}
Jinbo Xing, Long Mai, Cusuh Ham, Jiahui Huang, Aniruddha Mahapatra, Chi-Wing Fu, Tien-Tsin Wong, and Feng Liu.
\newblock {MotionCanvas: Cinematic Shot Design with Controllable Image-to-Video Generation}.
\newblock In \emph{SIGGRAPH}, 2025.

\bibitem[Xu et~al.(2026{\natexlab{a}})Xu, Yan, Wang, Zou, Hong, and Huang]{xu2026proxy2world}
Hongli Xu, Weilong Yan, Anbang Wang, Chunyu Zou, Siyu Hong, and Jingwei Huang.
\newblock {Proxy2World: Learning to Generate Worlds From Lightweight Proxies without Seeing Them}.
\newblock \emph{arXiv preprint arXiv:2609.35023}, 2026{\natexlab{a}}.

\bibitem[Xu et~al.(2026{\natexlab{b}})Xu, Shi, Wang, Song, Shao, Liang, Xiao, and Chen]{xu2026realcam}
Youcan Xu, Jiaxin Shi, Zhen Wang, Wensong Song, Feifei Shao, Chen Liang, Jun Xiao, and Long Chen.
\newblock {RealCam: Real-Time Novel-View Video Generation with Interactive Camera Control}.
\newblock \emph{arXiv preprint arXiv:2605.06051}, 2026{\natexlab{b}}.

\bibitem[Yu et~al.(2025{\natexlab{a}})Yu, Hu, Xing, and Shan]{yu2025trajectorycrafter}
Mark Yu, Wenbo Hu, Jinbo Xing, and Ying Shan.
\newblock {TrajectoryCrafter: Redirecting Camera Trajectory for Monocular Videos via Diffusion Models}.
\newblock In \emph{ICCV}, 2025{\natexlab{a}}.

\bibitem[Yu et~al.(2025{\natexlab{b}})Yu, Xing, Yuan, Hu, Li, Huang, Gao, Wong, Shan, and Tian]{yu2024viewcrafter}
Wangbo Yu, Jinbo Xing, Li Yuan, Wenbo Hu, Xiaoyu Li, Zhipeng Huang, Xiangjun Gao, Tien-Tsin Wong, Ying Shan, and Yonghong Tian.
\newblock {ViewCrafter: Taming Video Diffusion Models for High-Fidelity Novel View Synthesis}.
\newblock \emph{IEEE TPAMI}, 2025{\natexlab{b}}.

\bibitem[Zhang et~al.(2025)Zhang, Paiss, Zada, Karnad, Jacobs, Pritch, Mosseri, Shou, Wadhwa, and Ruiz]{zhang2025recapture}
David~Junhao Zhang, Roni Paiss, Shiran Zada, Nikhil Karnad, David~E. Jacobs, Yael Pritch, Inbar Mosseri, Mike~Zheng Shou, Neal Wadhwa, and Nataniel Ruiz.
\newblock {ReCapture: Generative Video Camera Controls for User-Provided Videos using Masked Video Fine-Tuning}.
\newblock In \emph{CVPR}, 2025.

\bibitem[Zhang et~al.(2018)Zhang, Isola, Efros, Shechtman, and Wang]{zhang2018unreasonable}
Richard Zhang, Phillip Isola, Alexei~A. Efros, Eli Shechtman, and Oliver Wang.
\newblock {The Unreasonable Effectiveness of Deep Features as a Perceptual Metric}.
\newblock In \emph{CVPR}, 2018.

\end{thebibliography}
}

\end{document}